\documentclass{article}

\usepackage{PRIMEarxiv}

\usepackage[utf8]{inputenc} 
\usepackage[T1]{fontenc}    
\usepackage{natbib}         
\usepackage{hyperref}       
\usepackage{url}            
\usepackage{booktabs}       
\usepackage{amsfonts}       
\usepackage{nicefrac}       
\usepackage{microtype}      
\usepackage{fancyhdr}       
\usepackage{graphicx}       
\graphicspath{{media/}}     
\usepackage{amsmath}
\usepackage{amssymb}
\usepackage{multirow}
\usepackage{algorithm}
\usepackage{algorithmic}

\title{When Do Redundancy Diagnostics for Frozen Representations Agree? A Preregistered, Cross-Domain Evaluation and a Shared Failure Mode}

\author{
  Mayukh Debnath, Manan Roy Choudhury \\
  Robotics and Autonomous Systems (AI)\\
  Arizona State University\\
  Tempe, USA\\
  \texttt{mdebnath@asu.edu, mroycho1@asu.edu} \\
}

\begin{document}
\maketitle

\begin{abstract}
Practitioners routinely combine frozen pretrained embeddings with cheap classical descriptor features, but naive concatenation of the two often fails to improve, or even degrades, downstream performance. We give a complete, self-contained formal specification to two complementary diagnostics for predicting when this will happen, each motivated by a separate, unpublished pilot analysis we conducted before this paper: a residualization-based conditional score, which explicitly removes from a pretrained embedding the part that is linearly predictable from a classical descriptor before testing whether what remains helps a downstream model, and a bidirectional-probing asymmetry score, which instead measures, without reference to any downstream label, how much more of the classical descriptor can be recovered from the embedding than the reverse. We identify and correct a previously undocumented small-sample failure in the residualization procedure, in which its principal-component step can retain enough capacity to memorize its own regression target and silently collapse the diagnostic to a degenerate value, and we identify a second, related but unfixable boundary condition in the asymmetry score's own specification. We then evaluate both diagnostics on a preregistered battery of sixteen task-and-encoder configurations, disjoint from the tasks used in our pilot work, spanning two scientific domains (protein property prediction and natural language understanding), four pretrained-encoder families, and two label types. We confirm that the two diagnostics agree significantly more than chance (Spearman correlation 0.890, $p<10^{-5}$) and that the residualization score's predicted sign matches the actual held-out outcome significantly more often than chance (12 of 16, $p=0.038$), matching the rates observed in our pilot work on genuinely new data. We also find that the permutation-based calibration used to guard against dimensionality-driven inflation is reliable only when the classical descriptor dimensionality is small relative to the number of training examples, and fails in a specific, diagnosable way otherwise; we trace this to the same underlying mechanism responsible for two further small-sample failures we document in each diagnostic separately. Finally, we show that while the diagnostics reliably predict whether using the pretrained representation at all is worthwhile, residualized fusion does not reliably outperform naive concatenation in held-out performance on this battery (7 of 16, not distinguishable from chance), narrowing the practical recommendation that follows from either diagnostic considered alone.
\end{abstract}


\section{Introduction}

Pretrained representations from large self-supervised models are now used as frozen input features across a wide range of scientific and industrial prediction problems, from estimating a protein's stability or binding affinity to classifying short passages of text \citep{bommasani2021opportunities, devlin2019bert, lin2023evolutionary}. These representations are rarely the only available source of information: practitioners in computational biology typically also have access to cheap, interpretable classical descriptors such as amino acid composition statistics, and practitioners in natural language processing typically have access to simple lexical descriptors such as term-frequency vectors. A long line of work on estimating whether a pretrained representation will transfer well to a new task has shown that deciding when a frozen representation is worth the cost of extracting it, and whether it should be combined with an existing cheap feature set, is itself a hard and unsolved prediction problem \citep{you2021logme, bao2019information, nguyen2020leep, tran2019transferability}.

A specific version of this problem motivates this paper directly: when a cheap classical descriptor is already available, simply concatenating it with a pretrained embedding frequently fails to improve performance over the classical descriptor alone, and sometimes makes performance worse. In preliminary, unpublished pilot work, we separately explored two related diagnostics for this failure. The first holds that pretrained embeddings allocate most of their variance to directions already predictable from the classical descriptor, distracting a regularized downstream model from the residual information that remains; this motivates a residualization procedure and a conditional score predicting whether removing this redundancy before fusion will help. The second uses bidirectional probing instead, concluding that classical descriptors are easy to recover from a pretrained embedding while the reverse is not true, and that this asymmetry predicts downstream utility. Both were piloted independently, on overlapping but not identical tasks, almost entirely at a single seed, and without testing whether either diagnostic's own ridge and principal-component machinery is vulnerable to the dimensionality-driven measurement biases recently documented for other representation-similarity metrics \citep{kornblith2019similarity, huh2024platonic, groger2026revisiting}. Because neither pilot analysis was independently published, we give both diagnostics their first complete, self-contained formal specification in Sections~\ref{sec:problem} and~\ref{sec:method} below.

Separately from this specific fusion-diagnostic literature, a broader body of work has studied what pretrained representations encode and how that information is organized. Probing classifiers have been used to show that frozen representations contain recoverable linguistic and biological structure \citep{hewitt2019structural, belinkov2022probing}, and recent interpretability work on superposition suggests a mechanistic reason why rare or subtle task-relevant signal might be compressed into low-variance directions of an embedding rather than its dominant ones \citep{elhage2022toy, bricken2023towards}. Applied work combining protein language model embeddings with classical physicochemical descriptors, and combining sentence embeddings with lexical features, has repeatedly observed the same inconsistent benefit from naive concatenation that motivates the two diagnostics above \citep{elnaggar2021prottrans, chen2018ifeature, reimers2019sentence}. What is missing from this literature is a confirmatory test, conducted on data that could not have influenced either diagnostic's design, of whether the two diagnostics agree with each other, whether either diagnostic's own sign prediction replicates out of sample, and whether either diagnostic's internal calibration machinery is itself free of the sample-size-dependent artifacts documented in the adjacent representation-similarity literature.

In this paper we do not propose a new feature-fusion architecture. We instead give both diagnostics from our pilot work a single, complete formal specification and a single open implementation that computes both on identical cross-validation folds, identify and fix a previously undocumented small-sample failure in the residualization diagnostic's own procedure, and run both diagnostics on a preregistered battery of task-and-encoder combinations that is disjoint from the tasks used during our pilot work. The battery spans two scientific domains, two label types, and four pretrained-encoder families at different scales, and every statistical test reported in this paper was specified, together with its target sample size from a power analysis, before any of the battery's data was collected.

The battery comprises seven protein property prediction tasks and three natural language understanding tasks, evaluated across the ESM-2, Ankh, MiniLM, and mpnet encoder families, yielding sixteen task-and-encoder configurations in total. We test three preregistered hypotheses: that the two diagnostics' scores agree with one another; that the residualization diagnostic's predicted sign matches the actual held-out outcome significantly more often than chance; and that the permutation-based calibration used to guard against dimensionality-driven measurement bias keeps the two diagnostics' raw and calibrated scores close to one another. Our contributions are as follows.

\begin{itemize}
\item \textbf{Specification and a fix.} We give RPLM-f and Directional Decodability their first complete formal specification and a shared implementation, and correct a small-sample failure in which RPLM-f's principal-component step memorizes its own target and silently collapses the score.
\item \textbf{Preregistered confirmation, with boundaries.} On a disjoint battery of sixteen configurations, the two diagnostics agree (Spearman 0.890) and RPLM-f's sign replicates (12 of 16, $p=0.038$); permutation calibration is reliable only when descriptor dimensionality is small relative to sample size, and the asymmetry score has a boundary condition that cannot be fixed.
\item \textbf{A narrower practical recommendation.} The diagnostics predict whether the pretrained representation is worth using at all, but residualized fusion does not reliably beat naive concatenation (7 of 16).
\end{itemize}

\section{Related Work}

\textbf{Transferability estimation.} A substantial literature estimates whether a pretrained model will transfer well to a target task without downstream training, via the joint distribution of source predictions and target labels \citep{nguyen2020leep}, conditional entropy \citep{tran2019transferability}, inter- versus intra-class feature variance \citep{bao2019information}, or the marginal likelihood of a Bayesian linear model on the frozen features \citep{you2021logme}. These estimators evaluate a representation in isolation; none conditions on an existing alternative feature set, precisely the setting in which naive concatenation is reported to fail.

\textbf{Probing and what representations encode.} Linear probing classifiers are a standard tool for measuring what is linearly recoverable from a frozen representation \citep{hewitt2019structural, belinkov2022probing}. Both diagnostics here can be understood as a particular kind of probe: one measures mutual recoverability between two feature sets, the other the marginal predictive value of what a simpler feature set cannot already explain.

\textbf{Representation geometry and superposition.} Interpretability work on superposition, which we draw on mechanistically in Section~\ref{sec:problem}, shows that models with fewer dimensions than useful features compress rarer features into shared, low-variance directions \citep{elhage2022toy, bricken2023towards}. Separately, work studying whether independently trained models converge toward a shared representation has shown that several widely used representation-similarity metrics are themselves inflated by model and feature dimensionality, correctable with permutation-based calibration \citep{huh2024platonic, groger2026revisiting, kornblith2019similarity}. Neither diagnostic evaluated in this paper was previously checked against this kind of calibration.

\textbf{Applied feature fusion in proteins and text.} Protein language model embeddings are frequently concatenated with classical physicochemical descriptors for downstream property prediction \citep{elnaggar2021prottrans, chen2018ifeature, lin2023evolutionary}, and sentence embeddings are frequently concatenated with lexical descriptors such as term-frequency vectors for text classification \citep{reimers2019sentence}. Both literatures report the same qualitative pattern that motivates this paper: concatenation helps on some tasks and hurts on others, with no settled explanation of which case will occur before running the experiment.

\textbf{This paper's position.} RPLM-f and Directional Decodability originated in separate, unpublished pilot analyses that this paper gives a complete, citable specification for the first time, with closed-form derivations, a corrected small-sample failure, and a direct test of each against the other and against the permutation-based calibration used elsewhere in the representation-similarity literature. We are not aware of any prior evaluation testing whether the two agree, or whether either's ridge and principal-component machinery is vulnerable to the dimensionality-driven calibration failures documented for other metrics; we address both gaps with a single preregistered, disjoint evaluation.

\section{Problem Formulation and Definitions}
\label{sec:problem}

We begin with a concrete example before introducing any general notation. Consider the task of predicting a protein's solubility from its amino acid sequence. A practitioner has two feature sources available for each protein: a short vector of classical physicochemical descriptors computed directly from the sequence, such as the frequency of each amino acid, and a dense vector produced by a pretrained protein language model that has seen millions of unrelated sequences during pretraining. In one concrete case drawn from this battery, it is possible to recover about fifty percent of the variance in the classical descriptor vector by linearly regressing it on the pretrained embedding, while only about ten percent of the variance in the embedding's own leading directions can be recovered by linearly regressing it on the classical descriptor. Reading these two numbers together says something specific: the pretrained embedding contains almost everything the classical descriptor contains, and a great deal more besides, while the classical descriptor on its own captures only a small slice of what the embedding represents. This asymmetry, and a closely related question of how much of that extra information is actually useful for predicting solubility rather than being pretraining noise, is what the two diagnostics in this paper are designed to measure.

\subsection{Why naive concatenation can fail}

Before giving formal definitions, it is worth asking why concatenating a pretrained embedding with a classical descriptor could ever make predictions worse, since adding more features to a sufficiently well-regularized model should never actively hurt. The explanation that motivates both diagnostics in this paper rests on how a standard regularized downstream model, such as a ridge regression or an L2-penalized logistic regression, actually uses its input directions once fitting begins. Such a model does not treat every input direction equally: directions along which the training data varies a great deal are fit with comparatively little shrinkage, while directions along which the training data varies only a little are shrunk aggressively toward zero by the same fixed regularization strength, regardless of how predictive those low-variance directions actually turn out to be for the task at hand. A pretrained embedding's shared subspace, the part already predictable from the classical descriptor, tends to carry most of the embedding's total variance, because it reflects broad, easily reconstructed statistical structure that both feature sets already agree on. Whatever structure the embedding adds beyond the classical descriptor, if any, is often confined to directions with much smaller variance, and a regularized downstream model will suppress those directions long before it suppresses the high-variance shared ones. When this happens, concatenating the embedding with the classical descriptor adds variance that competes for the same fixed regularization budget without buying the influence on the downstream model's predictions that its actual informativeness would otherwise justify, and held-out performance can fall rather than rise. This mechanism, rather than any property of the classical descriptor or the downstream task in isolation, is the premise both diagnostics evaluated in this paper are built to detect in advance. We refer to this mismatch between a direction's geometric variance and its actual relevance to the downstream task as the \emph{variance-relevance paradox} throughout this paper: the directions a regularized model trusts most are not reliably the directions that carry the most task-relevant information.

A second question follows immediately: why would a pretrained embedding's genuinely informative content end up concentrated in exactly the low-variance directions a downstream regularizer is most likely to suppress, rather than spread evenly across the embedding? One plausible mechanistic account comes from the study of superposition in trained neural networks. A model with fewer internal dimensions than the number of distinct features it would be useful to represent cannot give every feature a dedicated direction of its own; interpretability work has shown that such models instead represent many features as overlapping, only approximately orthogonal combinations of coordinates, with rarer or more subtle features typically occupying directions that contribute comparatively little to the representation's overall variance \citep{elhage2022toy, bricken2023towards}. A classical descriptor, by construction, captures broad and common statistical regularities, such as overall amino acid composition or lexical frequency, which are exactly the kind of high-frequency structure a self-supervised pretraining objective is likely to represent with large, easily recoverable variance as well. Rarer or more task-specific structure that a classical descriptor cannot capture is, by this account, more likely to be compressed into the embedding's remaining, lower-variance directions, which is precisely the residual subspace the diagnostics in this paper are designed to isolate and test for task-relevant content.

\subsection{Formal definitions}

We now define this setting formally. Let $X_p \in \mathbb{R}^{n \times d_p}$ denote the classical descriptor matrix for a task with $n$ training examples, with one row of classical features per example; let $X_e \in \mathbb{R}^{n \times d_e}$ denote the corresponding pretrained embedding matrix; and let $y \in \mathbb{R}^n$ denote the task labels. We say a direction in the embedding space is \emph{redundant} with the classical descriptor if it is linearly predictable from $X_p$ using a regularized linear regression fit on training data alone, and \emph{residual} if it is not. Writing $\hat{X}_e$ for the part of $X_e$ predictable from $X_p$ in this sense, we define the \emph{shared subspace} as the column space of $\hat{X}_e$ and the \emph{residual subspace} as the column space of
\begin{equation}
R \;=\; X_e - \hat{X}_e.
\label{eq:residual}
\end{equation}
The central empirical claim motivating both diagnostics evaluated in this paper is that pretrained embeddings allocate most of their variance to the shared subspace while concentrating task-relevant signal not already available from $X_p$ into the residual subspace $R$, and that a standard regularized downstream model trained on the naive concatenation $[X_p \,\|\, X_e]$ will systematically under-use $R$ because its directions carry much less variance than the shared subspace does.

\subsection{Residualization score}

The residualization diagnostic operationalizes this claim by explicitly computing $\hat{X}_e$ and $R$. Let $\tilde{X}_p$ denote $X_p$ after standardization and principal-component reduction, retaining the number of components that explain a variance threshold $\tau$ of $X_p$'s own variance, capped at a fraction $\gamma$ of the number of training examples. The projection is the closed-form ridge solution
\begin{equation}
\hat{X}_e \;=\; \tilde{X}_p \big(\tilde{X}_p^\top \tilde{X}_p + \lambda I\big)^{-1} \tilde{X}_p^\top X_e,
\label{eq:ridge-projection}
\end{equation}
with ridge penalty $\lambda$ selected by inner cross-validation, and $R$ is then given by Equation~\ref{eq:residual}. For $K$-fold outer cross-validation, a downstream model $M$, and a score function $s$ (for example, Spearman correlation or macro-averaged F1), the residualization score is the mean held-out performance gain from adding the residual block:
\begin{equation}
\Delta \;=\; \frac{1}{K}\sum_{k=1}^{K} \Big[\, s\big(M([X_p \,\|\, R]), y\big)\big|_{\text{fold }k} \;-\; s\big(M(X_p), y\big)\big|_{\text{fold }k} \,\Big].
\label{eq:delta}
\end{equation}
A positive $\Delta$ is interpreted as evidence that $R$ contains task-relevant signal and that the pretrained embedding is worth extracting and fusing; a non-positive $\Delta$ is interpreted as evidence that $X_p$ alone is sufficient. We refer to this residualization procedure together with its score $\Delta$ as \textbf{RPLM-f} throughout this paper, following the name used in our pilot work, where it stood for Residual PLM Feature fusion because that pilot analysis used only protein language model embeddings; we retain the name here for continuity even though this paper applies the identical procedure, unchanged, to the non-protein encoders in our battery as well.

\subsection{Asymmetry score}

The bidirectional-probing diagnostic operationalizes the same underlying claim differently, without reference to $y$. Let $\tilde{X}_p^{(k)}$ and $\tilde{X}_e^{(k)}$ denote $k$-component principal-component reductions of $X_p$ and $X_e$ respectively. Two cross-validated ridge probes give a coefficient of determination in each direction,
\begin{equation}
\mathrm{Dir\text{-}A} \;=\; R^2_{\mathrm{CV}}\big(X_e \rightarrow \tilde{X}_p^{(k)}\big), \qquad
\mathrm{Dir\text{-}B} \;=\; R^2_{\mathrm{CV}}\big(X_p \rightarrow \tilde{X}_e^{(k)}\big),
\label{eq:dir-a-b}
\end{equation}
We refer to this bidirectional probing procedure together with its summary statistic $\mathrm{Asym}$ as \textbf{Directional Decodability} throughout this paper, following the name used in our pilot work. The asymmetry score is their ratio,
\begin{equation}
\mathrm{Asym} \;=\; \frac{\mathrm{Dir\text{-}A}}{\max(\mathrm{Dir\text{-}B}, \epsilon)},
\label{eq:asym}
\end{equation}
with a small positive floor $\epsilon$ applied to the denominator to keep the ratio defined when $\mathrm{Dir\text{-}B}$ is at or below zero. $\mathrm{Dir\text{-}A}$ being high mainly confirms what is already expected: a higher-dimensional embedding can usually reconstruct a lower-dimensional classical descriptor reasonably well. The informative quantity is $\mathrm{Dir\text{-}B}$: if the classical descriptor cannot reconstruct much of the embedding in return, the embedding must contain substantial structure the classical descriptor does not have access to at all. An asymmetry score greater than one, driven by a comparatively low $\mathrm{Dir\text{-}B}$, is read as evidence that this extra structure exists; it is not, by itself, evidence that the extra structure is useful for any particular downstream task rather than being incidental structure left over from pretraining.

Why would a self-supervised objective produce this particular asymmetry rather than treating all content with comparable ease in both directions? Our pilot work's working account, the \textbf{Objective-Driven Compression Hypothesis}, holds that a masked or autoregressive token-prediction objective preferentially retains whichever input statistics are useful for predicting other tokens, only to the extent useful, rather than in a form supporting exact reconstruction. A classical descriptor summarizes exactly the low-level, token-adjacent statistics that influence plausible token substitutions during pretraining, so an embedding tends to predict them moderately well (moderate $\mathrm{Dir\text{-}A}$) without encoding them precisely enough to be reconstructed from the descriptor alone (low $\mathrm{Dir\text{-}B}$). This complements, rather than duplicates, the superposition-based account above: superposition explains why non-redundant content occupies low-variance directions at all, while this hypothesis explains why the asymmetry's direction favors the embedding; both are offered as plausible motivating mechanisms, not claims this paper tests directly. Unlike $\Delta$, $\mathrm{Asym}$ never looks at $y$, making it cheap to compute before running any downstream experiment, but its practical value depends entirely on predicting $\Delta$ reliably, which is exactly what our first preregistered hypothesis (Section~\ref{sec:setup}) tests.

Directional Decodability further classifies every task-and-encoder configuration into one of three regimes based on $\mathrm{Dir\text{-}A}$, $\mathrm{Dir\text{-}B}$, and $\mathrm{Asym}$ together, summarized in Table~\ref{tab:regime}. We report each configuration's regime alongside the full battery in Table~\ref{tab:battery}.

\begin{table}[t]
\caption{Regime classification under Directional Decodability, following our pilot work's taxonomy. $\epsilon$ is the small floor from Equation~\ref{eq:asym}; our implementation uses an asymmetry threshold of 1.5 and a negligibility threshold of 0.05 on $\mathrm{Dir\text{-}A}$ and $\mathrm{Dir\text{-}B}$.}
\label{tab:regime}
\begin{center}
\small
\begin{tabular}{llp{2.4in}}
\toprule
Regime & Criterion & Interpretation \\
\midrule
1 (Upstream) & $\mathrm{Asym} > 1.5$ and $\mathrm{Dir\text{-}A} \geq 0.05$ & The embedding's extra content is strongly asymmetric; the Objective-Driven Compression Hypothesis's predicted pattern holds clearly. \\
2 (Symmetric) & Neither Regime 1 nor Regime 3 & The classical descriptor and the embedding are comparably, if imperfectly, reconstructible from one another. \\
3 (Absent) & $\mathrm{Dir\text{-}A} < 0.05$ and $\mathrm{Dir\text{-}B} < 0.05$ & Neither probe recovers meaningful structure; $\mathrm{Asym}$ is uninformative and floored. \\
\bottomrule
\end{tabular}
\end{center}
\end{table}

\textbf{Null calibration.} Because both diagnostics rely on fitting regularized linear models whose number of input features can be comparable to $n$, we additionally define a null-calibrated version of each probe underlying Equation~\ref{eq:dir-a-b}. For a given probe with source $S$ and target $T$, let $\pi_m(T)$ denote the $m$-th independent row-permutation of $T$. The permutation null mean is
\begin{equation}
\mu_0 \;=\; \frac{1}{M}\sum_{m=1}^{M} R^2_{\mathrm{CV}}\big(S \rightarrow \pi_m(T)\big),
\label{eq:null-mean}
\end{equation}
and the calibrated score is
\begin{equation}
s_{\mathrm{cal}} \;=\; \max\big(R^2_{\mathrm{CV}}(S \rightarrow T) - \mu_0,\; 0\big).
\label{eq:calibrated}
\end{equation}
If a probe's raw score $R^2_{\mathrm{CV}}(S \rightarrow T)$ and its calibrated score $s_{\mathrm{cal}}$ differ by more than a small, preregistered tolerance, this indicates that the raw score is itself substantially influenced by the dimensionality of $S$ and $T$ relative to $n$, independent of any genuine signal in the data.

\section{Method: A Unified Redundancy Diagnostic}
\label{sec:method}

Algorithm~\ref{alg:unified} presents the unified procedure we use to compute both diagnostics, RPLM-f and Directional Decodability, together with their null calibration, on identical cross-validation folds for a single task-and-encoder configuration. The procedure takes the classical descriptor matrix $X_p$, the embedding matrix $X_e$, and the task labels $y$ as input, and returns the residualization score $\Delta$ (Equation~\ref{eq:delta}), the asymmetry score $\mathrm{Asym}$ (Equation~\ref{eq:asym}), and, optionally, the calibrated probe scores of Equation~\ref{eq:calibrated}. Every symbol in Algorithm~\ref{alg:unified} below refers to the identical quantity defined by the corresponding equation in Section~\ref{sec:problem}.

One design decision in Algorithm~\ref{alg:unified} departs from RPLM-f's original specification, which selected principal components by a fixed variance-explained threshold with no constraint relative to the number of training examples. When classical-descriptor dimensionality is large relative to the training sample size, this can retain nearly as many components as there are training examples, giving the subsequent regression enough capacity to closely fit rather than merely approximate its training targets; the residual representation then collapses toward zero variance by construction, and a downstream model learns to ignore it entirely, so held-out predictions become numerically indistinguishable from using the classical descriptor alone regardless of whether genuine residual signal exists. We verified this directly on one battery task (training sample size 250, classical-descriptor dimensionality 4000): the unconstrained rule retained 240 of a possible 249 components, and the residualization score's held-out comparison was exactly zero to machine precision. We therefore cap retained components at a fixed fraction of the training sample size regardless of the variance threshold; Appendix~A.4 verifies on matched synthetic data that this restores substantial residual variance rather than collapsing it. The cap is inactive, and reproduces the original specification exactly, whenever classical-descriptor dimensionality is small relative to the training sample size, the regime most of this paper's protein tasks fall into.

\begin{algorithm}[t]
\caption{Unified Redundancy Diagnostic for one task-and-encoder configuration}
\label{alg:unified}
\begin{algorithmic}[1]
\REQUIRE classical descriptor matrix $X_p$, embedding matrix $X_e$, labels $y$, number of outer folds $K$, number of inner folds $K'$, ridge penalty grid $A$, principal-component variance threshold $\tau$, principal-component capacity fraction $\gamma$, number of permutations $M$
\ENSURE residualization score $\Delta$, asymmetry score $\mathrm{Asym}$, optionally calibrated probe scores
\STATE Split the training examples into $K$ outer folds.
\FOR{each outer fold $k = 1, \dots, K$}
    \STATE Fit a ridge regression from $X_p$ to $X_e$ on the training portion of fold $k$ only, with the number of principal components retained from $X_p$ set to the smaller of: the number explaining variance threshold $\tau$, and $\gamma$ times the number of training examples in this fold; select the ridge penalty from $A$ by inner $K'$-fold cross-validation.
    \STATE Apply the fitted map to both the training and held-out portions of fold $k$ to obtain predicted embeddings, and subtract from the true embeddings to obtain the residual representation $R$ for both portions.
    \STATE Fit a downstream model on $X_p$ alone, and a second downstream model on $X_p$ concatenated with $R$, both on the training portion of fold $k$.
    \STATE Record the difference in held-out performance between the two downstream models on fold $k$.
\ENDFOR
\STATE Set $\Delta$ to the mean of the $K$ recorded differences.
\STATE Fit a cross-validated ridge probe from $X_e$ to a principal-component-reduced version of $X_p$, and a second probe from $X_p$ to a principal-component-reduced version of $X_e$, each using the same outer/inner fold and ridge-penalty-selection procedure as above but with no residualization step.
\STATE Set $\mathrm{Asym}$ to the ratio of the first probe's cross-validated coefficient of determination to the second's, flooring the denominator at a small positive constant if it is non-positive.
\IF{calibration is requested}
    \FOR{each of the two probes above}
        \FOR{$m = 1, \dots, M$}
            \STATE Permute the rows of the probe's target matrix and refit the identical probe.
        \ENDFOR
        \STATE Record the mean of the $M$ permuted scores as the probe's null mean.
        \STATE Set the probe's calibrated score to the observed score minus the null mean, floored at zero.
    \ENDFOR
\ENDIF
\RETURN $\Delta$, $\mathrm{Asym}$, and any calibrated scores
\end{algorithmic}
\end{algorithm}

\section{Experimental Setup}
\label{sec:setup}

\subsection{Preregistered hypotheses}

Before extracting any embeddings, we specified three confirmatory hypotheses and the sample size each needed for adequate power. H1: $\Delta$ and $\mathrm{Asym}$, computed on identical folds, are positively correlated across the battery (a two-sided test at 0.05; power analysis: 30 configurations at an assumed correlation of 0.5, or 14 at 0.7). H2: $\Delta$'s sign matches the actual held-out performance difference significantly more often than chance (one-sided exact binomial; 13 configurations give 88\% power against a null rate of 0.5, assuming a true rate of 0.85 matching our pilot analyses). H3: for a given probe, the calibrated score does not differ from the raw score by more than 0.02, an order of magnitude below the smallest asymmetry-score margin our pilot analyses had treated as decisive. The comparison between residualized fusion and naive concatenation (Section~\ref{sec:results}) is a secondary, non-preregistered analysis we report in full because it directly tests whether any benefit is a simple benefit of more features rather than of residualization specifically.

\subsection{Datasets}

We selected seven protein property prediction tasks and three natural language understanding tasks, chosen specifically to be disjoint from the particular task-and-split combinations used during our own pilot development of the two diagnostics, and in several cases chosen to maximize the distributional shift between training and test sequences beyond what our pilot work had examined, so that our preregistered battery provides new evidence under harder generalization conditions than either diagnostic had previously been exposed to.

Melting temperature regression uses a large-scale protein thermal stability atlas's own cluster-based split, which keeps similar sequences together on one side of the partition rather than at random, preventing near-duplicate leakage \citep{jarzab2020meltome}. The two mutation-depth tasks, viral capsid fitness \citep{bryant2021deep} and protein binding fitness \citep{wu2016adaptation}, each hold out all sequences beyond a fixed number of mutations from a reference; we chose the held-out depth on each dataset to go further than our own pilot analyses had tested, so the battery provides new evidence under a harder generalization gap than either diagnostic had previously faced, rather than repeating an already-examined condition. Protein fold classification uses a remote-homology benchmark's fold-level holdout, which permits folds seen in training to reappear in the test set while requiring generalization to new sequences within each fold \citep{rao2019evaluating}; its unfiltered label set contains 1193 classes with a long tail supported by only one or two training examples, which we verified produces floor-level, uninformative scores under a class-balanced metric regardless of which features are used, so we filtered to the 400 classes with at least five training examples, an explicit and documented deviation we retain alongside the unfiltered result in our released data. Finally, three natural language understanding tasks cover binary and three-way sentence-relationship classification and binary reading comprehension \citep{wang2018glue, wang2019superglue}, none of which appeared in our own pilot text evaluations.

Appendix~A.2 (Table~\ref{tab:datasets}) summarizes every task's domain, label type, sample sizes, and classical-descriptor dimensionality.

\subsection{Encoders}

For the protein tasks we extract representations from two scales of one encoder family and one representation from a second, architecturally distinct family: an eight-million-parameter and a six-hundred-fifty-million-parameter protein language model from the same training lineage \citep{lin2023evolutionary}, and a base-scale encoder from an independently trained family built on a different pretraining objective \citep{elnaggar2021prottrans}. This combination lets us separate within-family scaling effects from cross-family architectural effects when interpreting disagreements between the two diagnostics. For the text tasks we extract representations from two scales of a single sentence-embedding family \citep{reimers2019sentence}. For sentence-pair tasks we form features for both the classical descriptor and the pretrained embedding using the same interaction construction, concatenating each sentence's own feature vector, their element-wise absolute difference, and their element-wise product, so that the classical and pretrained feature sets remain on a comparable footing.

Appendix~A.2 (Table~\ref{tab:encoders}) summarizes the five pretrained encoders used across the battery.

\subsection{Classical baseline features}

For protein tasks the classical descriptor is a concatenation of amino acid composition, dipeptide composition, and two physicochemical composition and transition statistics computed directly from each sequence with no reference to any pretrained model \citep{chen2018ifeature}. For text tasks the classical descriptor is a term-frequency-inverse-document-frequency vector restricted to the most common one thousand unigrams and bigrams observed in the training split, fit on training data only to avoid vocabulary leakage from the test split. We use the same two families of classical descriptors throughout, rather than tuning a different classical feature set per task, so that any observed variation in diagnostic behavior across tasks cannot be attributed to an uncontrolled change in baseline feature quality.

\subsection{Fusion configurations compared}

For every configuration we report four downstream variants trained with the same model and cross-validation protocol: the classical descriptor alone; the embedding alone; naive concatenation; and the residualized fusion from Algorithm~\ref{alg:unified}. Reporting all four, not only residualized fusion against the classical descriptor alone, rules out the simpler explanation that any benefit comes merely from more total information rather than from residualization itself; we return to this in Section~\ref{sec:results}.

\subsection{Metrics}

Regression tasks are evaluated by Spearman rank correlation between predicted and true labels on the held-out test split. Classification tasks are evaluated primarily by macro-averaged F1 score, which weights every class equally regardless of how many training examples support it, and secondarily by plain accuracy, which weights classes by their frequency; we report both because macro-averaged F1 is more informative for diagnosing whether a method helps on rare classes specifically, while accuracy is less sensitive to the long-tail filtering decision described above.

\subsection{Downstream model and hyperparameters}

All downstream models are fit on standardized features. For regression tasks the downstream model is a ridge regression with its penalty selected from a fixed grid by cross-validation; for classification tasks it is a regularized multinomial logistic regression. Algorithm~\ref{alg:unified}'s outer and inner cross-validation use five and three folds respectively, its ridge penalty grid spans four orders of magnitude, its principal-component variance threshold is 0.99, its principal-component capacity fraction is 0.2, its bidirectional probes reduce the target to 32 principal components, and its permutation calibration, where run, uses 20 permutations. All reported random-splitting procedures use a single fixed random seed; we return to this as a limitation in Section~\ref{sec:limitations}. Embedding extraction was performed on single graphics processing unit allocations on a shared academic compute cluster; all diagnostic computation is performed on central processing units only and completes in at most several tens of minutes per configuration in our implementation.

\section{Results}
\label{sec:results}

Table~\ref{tab:battery} reports the full preregistered battery of sixteen task-and-encoder configurations: the residualization score $\Delta$ from RPLM-f, the asymmetry score from Directional Decodability, and the four fusion configurations' held-out performance, for every configuration.

\begin{table}[t]
\caption{The full preregistered battery. Phys, Emb, Cat, and Res denote the classical-descriptor-alone, embedding-alone, naive-concatenation, and residualized-fusion held-out scores respectively, on each task's own metric (Spearman correlation for regression tasks, macro-averaged F1 for classification tasks). Delta is the RPLM-f residualization score and Asym is the Directional Decodability asymmetry score, both computed on training data only. Regime follows the classification in Table~\ref{tab:regime}.}
\label{tab:battery}
\begin{center}
\footnotesize
\begin{tabular}{llrrrcrrrr}
\toprule
Task & Encoder & $n_{\text{train}}$ & Delta & Asym & Regime & Phys & Emb & Cat & Res \\
\midrule
Meltome & ESM-2-8M & 22156 & 0.102 & 1.431 & 2 & 0.399 & 0.484 & 0.502 & 0.502 \\
Meltome & ESM-2-650M & 22156 & 0.228 & 1.808 & 1 & 0.399 & 0.619 & 0.617 & 0.615 \\
Meltome & Ankh-base & 22156 & 0.144 & 1.981 & 1 & 0.399 & 0.485 & 0.511 & 0.511 \\
AAV & ESM-2-8M & 70002 & 0.119 & 1.429 & 2 & 0.492 & 0.500 & 0.589 & 0.589 \\
AAV & ESM-2-650M & 70002 & 0.147 & 1.434 & 2 & 0.492 & 0.342 & 0.340 & 0.316 \\
AAV & Ankh-base & 70002 & 0.133 & 1.257 & 2 & 0.492 & 0.617 & 0.650 & 0.646 \\
GB1 & ESM-2-8M & 2990 & 0.082 & 0.982 & 2 & 0.761 & 0.782 & 0.743 & 0.755 \\
SCOP fold & ESM-2-8M & 10890 & 0.292 & 1.424 & 2 & 0.021 & 0.085 & 0.070 & 0.078 \\
SCOP fold & ESM-2-650M & 10890 & 0.535 & 1.832 & 1 & 0.021 & 0.109 & 0.101 & 0.108 \\
SCOP fold & Ankh-base & 10890 & 0.592 & 2.130 & 1 & 0.021 & 0.155 & 0.152 & 0.146 \\
WNLI & MiniLM & 635 & 0.021 & 0.943 & 2 & 0.098 & 0.191 & 0.158 & 0.204 \\
WNLI & mpnet & 635 & 0.007 & 1.015 & 2 & 0.098 & 0.168 & 0.182 & 0.168 \\
CB & MiniLM & 250 & $-$0.007 & 0.000 & 3 & 0.437 & 0.542 & 0.476 & 0.474 \\
CB & mpnet & 250 & $-$0.010 & 0.000 & 3 & 0.437 & 0.537 & 0.499 & 0.511 \\
BoolQ & MiniLM & 9427 & $-$0.012 & 0.859 & 2 & 0.618 & 0.595 & 0.596 & 0.592 \\
BoolQ & mpnet & 9427 & 0.004 & 0.855 & 2 & 0.618 & 0.627 & 0.629 & 0.624 \\
\bottomrule
\end{tabular}
\end{center}
\end{table}

\subsection{H1: Agreement between the two diagnostics}

\begin{figure}[t]
\begin{center}
\includegraphics[width=0.48\linewidth]{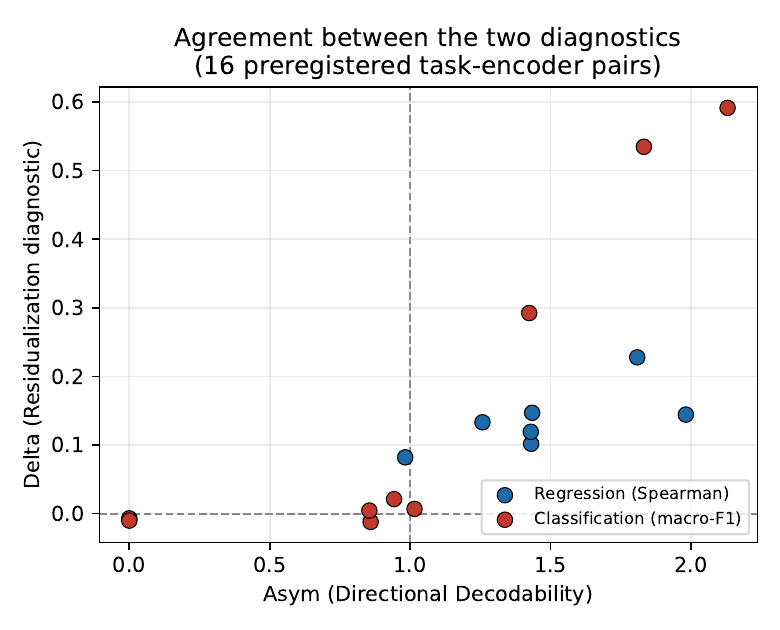}
\end{center}
\caption{The residualization score plotted against the asymmetry score for all sixteen preregistered configurations, colored by metric family. Dashed lines mark the decision boundary for each score (zero for the residualization score, one for the asymmetry score).}
\label{fig:h1}
\end{figure}

Across all sixteen configurations, $\Delta$ and $\mathrm{Asym}$ are strongly positively correlated (Spearman 0.890, $p<10^{-5}$), confirming H1; Figure~\ref{fig:h1} shows this directly, and Table~\ref{tab:h1} breaks the correlation down by metric family. The classification subset is highly significant on its own; the regression subset's correlation strengthened as we added a third protein regression task beyond our minimum preregistered target, but remains short of conventional significance at $n=7$, consistent with our power analysis indicating considerably more configurations are needed to detect a correlation of this size reliably. We report this honestly as directionally consistent with, but not independently confirming, H1 within the regression subset, rather than treating a marginal $p$-value as resolved. Sign agreement between the two scores holds for thirteen of sixteen configurations.

\begin{table}[t]
\caption{H1 agreement between the residualization score and the asymmetry score, overall and within each metric-family subset. $n$ is the number of configurations in each row.}
\label{tab:h1}
\begin{center}
\small
\begin{tabular}{lrrrrr}
\toprule
Subset & $n$ & Pearson $r$ & Pearson $p$ & Spearman $r$ & Spearman $p$ \\
\midrule
All configurations & 16 & 0.742 & 0.0010 & 0.890 & $<$0.0001 \\
Classification (macro-F1) & 9 & 0.862 & 0.0028 & 0.879 & 0.0018 \\
Regression (Spearman) & 7 & 0.688 & 0.0875 & 0.750 & 0.0522 \\
\bottomrule
\end{tabular}
\end{center}
\end{table}

\subsection{H2: Does the residualization score's sign replicate?}

Twelve of the sixteen configurations show sign agreement between the residualization score and the actual held-out performance difference between residualized fusion and the classical descriptor alone (75.0\%); a one-sided exact binomial test against a chance rate of 0.5 rejects the null hypothesis ($p=0.038$), confirming H2. This matches the sign-correct rates observed during our own earlier, unpublished pilot analyses of the two diagnostics (9 of 10 and 14 of 16 configurations respectively), now replicated on a battery that could not have influenced either diagnostic's design or hyperparameters. The margin of statistical significance narrowed as the battery grew from an earlier interim analysis of fifteen configurations (12 of 15, $p=0.018$) to the full sixteen reported here, because the additional protein regression task we added specifically to strengthen the regression subset for H1 produced a fourth disagreement rather than resolving an existing one; we view this narrowing as expected statistical behavior under honest, continued data collection rather than as evidence against H2, which remains significant.

The four disagreements (Table~\ref{tab:battery}) are informative in different ways. On the viral capsid fitness task, the mid-scale encoder's raw embedding score falls below both the smaller encoder's and the classical descriptor's own score, and naive concatenation and residualized fusion both inherit this degradation; this is a scaling anomaly within one encoder family on one task, not a general failure, since all three AAV encoders sit in the same regime (Table~\ref{tab:battery}) with no indication from the asymmetry score alone that this particular encoder would underperform. The fold classification task shows the opposite, clean pattern, with all three encoders agreeing in sign and asymmetry increasing monotonically with encoder scale alongside the actual gain. On the binding fitness task, naive concatenation performs worse than the classical descriptor alone, and residualized fusion only partially recovers this loss; this task's asymmetry score, 0.982, sits closer to the uninformative boundary of one than any other configuration in the battery. The remaining two disagreements occur on the three-class natural language inference task under both encoders, discussed in Section~\ref{subsec:boundary}.

\subsection{H3: Reliability of the null calibration}

We checked the permutation-based calibration on four configurations, chosen to span both task types and both a small and a large ratio of classical-descriptor dimensionality to training sample size. Three configurations, spanning both protein regression and protein classification at training sample sizes from roughly eleven thousand to seventy thousand, show raw and calibrated scores agreeing well inside the preregistered tolerance in both probe directions. The fourth, the binary natural language inference task at a training sample size of 635 against a classical-descriptor dimensionality of 4000, fails badly in both directions, with one probe direction's calibrated score exceeding one, which is not a meaningful value for a coefficient of determination. The direction of this failure is informative: the permutation null's mean score was strongly negative in both probe directions on this task, rather than positive, so this is not the positive inflation that motivated our concern in Section~\ref{sec:problem}, but a related failure in which the null baseline itself becomes large and unstable once the classical descriptor's dimensionality approaches the training sample size, and the simple subtract-the-null-mean calibration does not produce a trustworthy correction in that regime.

\begin{table}[t]
\caption{H3 null-calibration checks. Diff is the absolute difference between the raw and calibrated probe score; our preregistered tolerance is 0.02. The asterisk marks a calibrated value that exceeds one, which is not a meaningful coefficient of determination.}
\label{tab:h3}
\begin{center}
\footnotesize
\begin{tabular}{llrrrrrrc}
\toprule
\multirow{2}{*}{Task} & \multirow{2}{*}{Encoder} & \multirow{2}{*}{$n_{\text{train}}$} & \multirow{2}{*}{$d_p$} & \multicolumn{2}{c}{Dir-A} & \multicolumn{2}{c}{Dir-B} & \multirow{2}{*}{Result} \\
 & & & & raw & diff & raw & diff & \\
\midrule
Meltome & ESM-2-8M & 22156 & 498 & 0.347 & 0.003 & 0.243 & 0.009 & Pass \\
AAV & ESM-2-8M & 70002 & 498 & 0.760 & 0.001 & 0.532 & 0.005 & Pass \\
SCOP fold & ESM-2-8M & 10890 & 498 & 0.375 & 0.005 & 0.264 & 0.011 & Pass \\
WNLI & MiniLM & 635 & 4000 & 0.832 & 0.049 & 0.883 & 0.139$^*$ & Fail \\
\bottomrule
\end{tabular}
\end{center}
\end{table}

Table~\ref{tab:h3} reports all four checks together, supporting a conclusion specific to the dimensionality-to-sample-size ratio rather than to task type or domain: the two protein regression tasks and the protein classification task all pass cleanly, sharing $d_p=498$ against training sizes in the tens of thousands, while the natural language task is the only one with $d_p$ comparable to its sample size, and the only one that fails. We therefore report H3 as confirmed specifically when classical-descriptor dimensionality is small relative to training sample size, and as failing in a diagnosable way otherwise.

\subsection{A further boundary condition in the bidirectional-probing diagnostic}
\label{subsec:boundary}

The three-class natural language inference task, with only 250 training examples against a classical-descriptor dimensionality of 4000, shows a degenerate asymmetry score of exactly zero under both encoders. Unlike RPLM-f's small-sample failure, this cannot be fixed within Directional Decodability as specified, since its probe has no analogous capacity cap; Appendix~A.4 gives the full mechanism and argues it shares a root cause with RPLM-f's failure and the H3 calibration failure above, all three arising once predictor features approach the number of training examples.

\subsection{Does residualization outperform naive concatenation?}
\label{subsec:component}

The residualization procedure's specific contribution is the claim that removing redundancy before fusion outperforms simply concatenating the two feature sets; we test this using the four configurations in Table~\ref{tab:battery} (full breakdown in Appendix~A.3). Naive concatenation outperforms the classical descriptor alone in thirteen of sixteen cases. Residualized fusion outperforms naive concatenation in only seven of sixteen, indistinguishable from chance ($p=0.80$, mean difference 0.0016); the one meaningful margin is the natural language inference task under its smaller encoder (+0.045), with every other difference too small to expect replication under a different seed. We therefore report a narrower conclusion than our pilot analyses' emphasis on residualization as superior to concatenation: $\Delta$ reliably predicts whether fusion is worthwhile at all, but not that residualization specifically beats naive concatenation.

\section{Limitations}
\label{sec:limitations}

Every result uses a single random seed, so a disagreement at one seed could differ at another, particularly for small-sample configurations. The regression subset has only seven configurations, short of the power analysis's target, so its correlation is consistent with, but does not independently establish, regression-task agreement. Our H3 check covers only four configurations, and our natural language tasks use each benchmark's standard validation split since test labels are not public, so these are not leaderboard-comparable.

\section{Conclusion}

We gave RPLM-f and Directional Decodability their first complete formal specification and evaluated both on a preregistered, disjoint battery of sixteen configurations, confirming our pilot analyses' central claims: the two diagnostics agree significantly more than chance, and RPLM-f's sign prediction replicates significantly more often than chance. Calibration is reliable only when classical-descriptor dimensionality is small relative to sample size; a related boundary condition in Directional Decodability cannot be fixed without changing what it measures; and $\Delta$ predicts whether fusion helps at all without reliably showing residualization beats naive concatenation. We release our implementation for future work.

\bibliography{references}
\bibliographystyle{unsrt}

\appendix
\section{Appendix}

This appendix reports additional detail in support of the main text, organized by topic. We avoid mathematical notation throughout this appendix and refer readers to Sections 3 and 4 of the main text for formal definitions.

\subsection{Full task and split rationale}

For every task in the battery, we chose the specific train and test partition for a stated reason rather than by default. For the melting temperature task, we used the benchmark's own cluster-based partition, which places entire groups of similar sequences on only one side of the split, because a random partition would place near-duplicate sequences on both sides and overstate how well a model generalizes to genuinely new proteins. For the viral capsid fitness task and the protein binding fitness task, we used partitions that train on sequences within a small number of mutations from a reference sequence and test on sequences with more mutations than that, and in both cases we chose a partition that goes one step further than any partition examined in our own pilot analyses on the same underlying dataset, so that our results would say something new about a harder, previously unexamined version of a task our pilot work had already flagged as uncertain, rather than repeating a condition already well covered by that pilot work. For the protein fold classification task, we used the benchmark's fold-level holdout, which allows previously seen folds to reappear in the test set while requiring generalization to new sequences within each fold, because this is the condition the benchmark's own original authors report as their primary evaluation setting.

\subsection{Dataset and encoder details}

Table~\ref{tab:datasets} summarizes every task's domain, label type, sample sizes, and classical-descriptor dimensionality, and Table~\ref{tab:encoders} summarizes the five pretrained encoders used across the battery, including each encoder's family, scale, embedding dimension, and pooling method.

\begin{table}[h]
\caption{Summary of the seven battery tasks. $d_p$ is the classical-descriptor dimensionality (identical across encoders for a given task); $n_{\text{train}}$ and $n_{\text{test}}$ follow each benchmark's own designed split, described in Appendix~A.1.}
\label{tab:datasets}
\begin{center}
\small
\begin{tabular}{llllrrr}
\toprule
Task & Domain & Label type & Split basis & $n_{\text{train}}$ & $n_{\text{test}}$ & $d_p$ \\
\midrule
Meltome & Protein & Regression & Sequence-cluster & 22156 & 2826 & 498 \\
AAV & Protein & Regression & Mutation depth ($>$7 held out) & 70002 & 12581 & 498 \\
GB1 & Protein & Regression & Mutation depth ($>$3 held out) & 2990 & 5743 & 498 \\
SCOP fold & Protein & Classification (400-way) & Fold-level holdout & 10890 & 678 & 498 \\
WNLI & Text & Classification (binary) & Standard benchmark split & 635 & 71 & 4000 \\
CB & Text & Classification (3-way) & Standard benchmark split & 250 & 56 & 4000 \\
BoolQ & Text & Classification (binary) & Standard benchmark split & 9427 & 3270 & 4000 \\
\bottomrule
\end{tabular}
\end{center}
\end{table}

\begin{table}[h]
\caption{Summary of the five pretrained encoders. Embedding dimension $d_e$ is reported per sentence for the two text encoders; sentence-pair tasks apply the interaction construction described in Section~5.2, quadrupling $d_e$.}
\label{tab:encoders}
\begin{center}
\small
\begin{tabular}{lllrl}
\toprule
Encoder & Family & Domain & $d_e$ & Pooling \\
\midrule
ESM-2-8M & ESM-2 & Protein & 320 & Class token \\
ESM-2-650M & ESM-2 & Protein & 1280 & Class token \\
Ankh-base & Ankh (encoder-decoder) & Protein & 768 & Mean over residues \\
MiniLM & Sentence-BERT & Text & 384 & Mean over tokens \\
mpnet & Sentence-BERT & Text & 768 & Mean over tokens \\
\bottomrule
\end{tabular}
\end{center}
\end{table}

\subsection{Component-responsibility breakdown}

Table~\ref{tab:component} reports the full breakdown underlying Section~\ref{subsec:component}'s comparison between residualized fusion and naive concatenation.

\begin{table}[h]
\caption{Component-responsibility summary across all sixteen configurations: how often each fusion configuration outperforms a simpler alternative. The $p$-value is a two-sided exact binomial test against a chance rate of 0.5, reported where the comparison tests whether a specific mechanism, rather than mere feature quantity, is responsible for an observed gain.}
\label{tab:component}
\begin{center}
\small
\begin{tabular}{lrrc}
\toprule
Comparison & Count & Rate & $p$ (vs. chance) \\
\midrule
Embedding alone $>$ classical descriptor alone & 14/16 & 87.5\% & -- \\
Naive concatenation $>$ classical descriptor alone & 13/16 & 81.3\% & -- \\
Residualized fusion $>$ classical descriptor alone & 13/16 & 81.3\% & -- \\
Residualized fusion $>$ naive concatenation & 7/16 & 43.8\% & 0.80 \\
\bottomrule
\end{tabular}
\end{center}
\end{table}

\subsection{Long-tail class filtering for fold classification}

The protein fold classification task's unfiltered label set contains 1193 distinct classes drawn from 12305 training examples, with a small number of classes containing over a thousand training examples and several hundred classes containing fewer than five. Evaluating with a class-balanced metric on this unfiltered label set produced scores below 0.07 under every one of the four fusion configurations we tested, with differences between configurations too small to interpret given how many classes have almost no training support. After observing this, we filtered the label set to the 400 classes supported by at least five training examples, which raised every configuration's score by roughly a factor of two to four and produced the clean, monotonic pattern across encoder scales reported in the main text. We report both the unfiltered and filtered results as part of our released data so that this filtering decision is fully auditable; the filtered result is the one we treat as part of the confirmatory battery, and the unfiltered result is retained only as supporting evidence for why the filtering was necessary.

\subsection{Additional detail on both diagnostics' small-sample failures}

We verified the mechanism behind RPLM-f's small-sample failure with a controlled experiment separate from the main battery. Using synthetic data matching the affected task's dimensions exactly, two hundred fifty training examples and a classical descriptor with four thousand columns, we confirmed that the original, uncapped procedure retains two hundred forty principal components out of a possible two hundred forty nine, and that the resulting residual representation's variance on the training data collapses to a value indistinguishable from zero. After introducing the capacity cap described in the main text, the same synthetic configuration produces a residual representation whose variance is approximately eighty percent of the original embedding's variance, confirming that the cap restores a residual representation with real content rather than merely changing a number without changing what the procedure actually computes.

Directional Decodability's boundary condition on the three-class natural language inference task cannot be fixed the same way, because capping the probe's source-side dimensionality would mean computing a different quantity than Dir-B as specified, not a corrected version of it; our pilot analyses never tested the diagnostic at a training sample size this small relative to classical-descriptor dimensionality (the smallest comparable natural language task we had previously examined used roughly ten times as many training examples). We report this as a genuine, previously unexamined boundary condition of the diagnostic as specified. It shares a root cause with both RPLM-f's small-sample failure above and the H3 calibration failure in the main text: in all three cases, fitting a high-capacity linear or ridge model becomes unstable once the number of predictor features approaches the number of available training examples, manifesting as a different symptom in each of the three places this condition can arise across the two diagnostics.

\subsection{Compute and software}

Embedding extraction for the protein tasks was performed on single graphics processing unit allocations on a shared academic high-performance computing cluster, using publicly released pretrained weights for every encoder family with no additional fine-tuning. Embedding extraction for the natural language tasks was performed similarly, using publicly released sentence-embedding weights. All diagnostic computation, including every cross-validation fold, ridge penalty search, and permutation used for calibration, was performed on central processing units only, using standard open-source numerical and machine learning libraries, and no individual configuration's diagnostic computation required more than a few tens of minutes of wall-clock time in our implementation. We release our full implementation, including the embedding extraction scripts, the classical descriptor construction scripts, the diagnostic implementation with the capacity cap described in the main text, and the analysis scripts used to produce every number and figure in this paper, so that the battery can be extended or independently reproduced in full.

\subsection{Full numeric results table}

Table~\ref{tab:battery} in the main text reports every number referenced in this paper's results section. No additional task-and-encoder configurations beyond the sixteen reported there were run as part of the confirmatory battery; the unfiltered fold-classification result and the accuracy-based secondary metric for that same task, both discussed in this appendix and in the main text respectively, are retained in our released data as clearly labeled supporting material rather than as additional confirmatory configurations.

\end{document}